\documentclass[letterpaper]{article}
\usepackage[preprint]{aaai2027}
\usepackage[hyphens]{url}
\usepackage{graphicx}
\graphicspath{{Fig/}{img/}}
\usepackage{natbib}
\usepackage{caption}
\usepackage{amsmath}
\usepackage{amssymb}
\usepackage{bm}
\usepackage{colortbl}
\usepackage{multirow}
\usepackage{tabularx}
\usepackage{booktabs}
\usepackage{selot-arxiv}

\definecolor{lightergray}{gray}{0.91}

\newcommand{\minisection}[1]{\smallskip\noindent\textbf{#1}}

\title{Evidence First, Adapt Second: Selective Evidence-Guided Low-Rank Optimal Transport for Test-Time Adaptation of Vision-Language Models}
\author{
    Maoqi Liu,
    Quan Fang\corresponding,
    Yuhao Wu,
    Tianle Hao,
    Yile Li
}
\affiliations{
    Beijing University of Posts and Telecommunications\\
    qfang@bupt.edu.cn
}

\begin{document}

\maketitle

\begin{abstract}
Test-time transformations can expose discriminative content, but they may
also remove the target object or emphasize spurious regions. Existing VLM
test-time adaptation methods commonly use confidence both to select views and
to supervise adaptation through their aggregate prediction. Confidence can
rank observations for evidence construction, but it does not specify how
their potentially conflicting class support should guide adaptation;
aggregation further removes this observation-level structure.
We therefore introduce Selective Evidence-Guided Low-Rank Optimal Transport
(SELOT), which constructs evidence before using it to adapt the classifier.
SELOT first selects views by predictive entropy and fixes
reference-view-anchored candidate support, then uses a view-to-candidate
transport plan to steer normalized text prototypes through a shared
low-dimensional spectral code. Both pretrained encoders remain frozen. Under
a matched five-dataset control, structured transport improves over
marginal-entropy steering by 1.30 accuracy points, with lower calibration
error and fewer harmful changes to initially correct predictions. SELOT is
evaluated on ImageNet distribution shifts and ten fine-grained datasets; on
ImageNet-A with ViT-B/16, it reduces peak memory by 88.4\% and latency
by 29.1\% relative to TPT. Code will be released at
\url{https://github.com/Estrellajer/SELOT}.
\end{abstract}

\begin{figure}[t]
    \centering
    \includegraphics[width=\columnwidth]{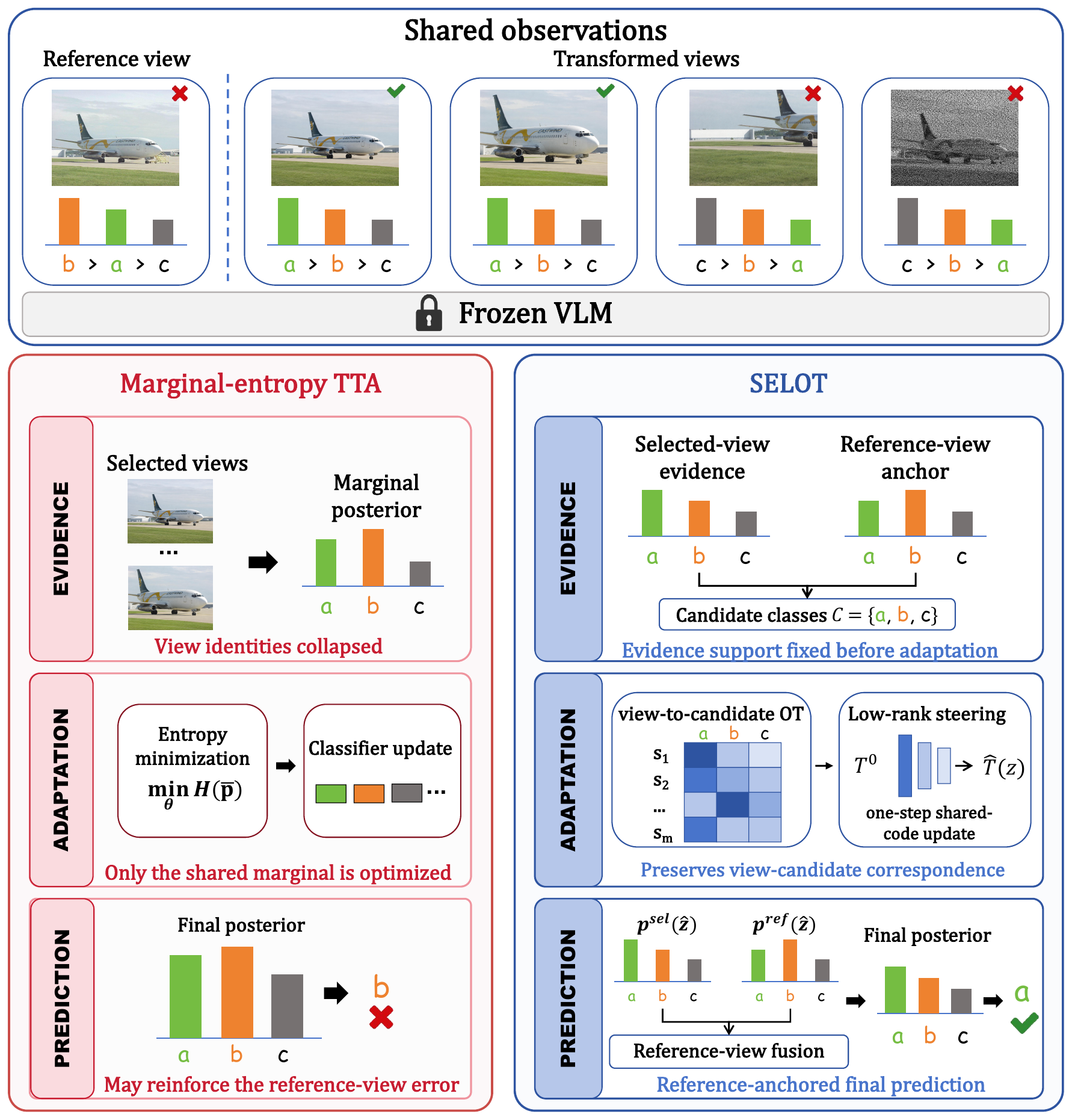}
    \caption{Evidence first, adapt second. Marginal-entropy TTA collapses
    selected views into a shared posterior. SELOT instead fixes selected-view
    evidence, the reference-view anchor, and candidate support before
    view-to-candidate OT, then fuses the two adapted prediction branches.}
    \label{fig:teaser}
\end{figure}

\section{Introduction}
Vision-Language Models (VLMs), such as CLIP~\cite{radford2021learning} and SigLIP~\cite{zhai2023sigmoid}, recognize images by comparing visual embeddings with natural-language class prototypes. Under distribution shift, test-time transformations can expose object parts that the reference view underrepresents, but they can also remove the object or magnify spurious regions~\cite{hendrycks2021many,hendrycks2021natural,recht2019imagenet}. Episodic Test-Time Adaptation (TTA) must therefore decide how to use heterogeneous observations without labels, source data, or information from previous test samples.

Existing VLM TTA methods commonly use confidence both to select observations and to supervise adaptation. Prompt tuning methods such as TPT~\cite{shu2022test}, for example, retain confident transformations and minimize the entropy of their aggregate prediction. Calibration-aware prompt tuning and spectral latent steering change the auxiliary objective or update parameterization, yet retain TPT-style marginal supervision over aggregated views~\cite{yoon2024c,dafnis2025sts}. Aggregating the retained predictions before adaptation removes the identity of individual observations: the update no longer represents whether different views support the same class, expose competing alternatives, or disagree with an erroneous reference prediction. Confidence filtering can exclude many severely corrupted views, but it does not resolve this evidence-representation problem.

This motivates our central distinction: \emph{which observations should constitute evidence, and how that evidence should modify the classifier, are separate decisions}. Confidence provides a label-free ranking signal for the former, whereas the latter requires an objective that retains view--class correspondence rather than reducing the selected observations to a shared marginal posterior during adaptation.

We propose a reference-view-anchored view-to-candidate transport objective that explicitly represents this observation-level support during adaptation. As illustrated in Figure~\ref{fig:teaser}, Selective Evidence-Guided Low-Rank Optimal Transport (SELOT) first uses predictive entropy to retain a compact set of observations and preserves the deterministically preprocessed reference view as a separate branch. The union of classes favored by the selected-view and reference-view predictions defines candidate support before any update. SELOT then formulates adaptation as structured optimal transport (OT): retained views supply source mass, an agreement-biased distribution over the candidate classes supplies target mass, and view--class compatibility defines the transport cost. Unlike marginal entropy, the resulting plan remains indexed by both view and class, allowing different observations to place weight on different candidate classes.

Building on spectral latent steering~\cite{dafnis2025sts}, SELOT instantiates its reference-anchored transport objective in a compact update space. It restricts prototype updates to a dominant subspace of the frozen text prototypes and optimizes only a shared low-dimensional code. Prototype normalization makes the resulting displacement class-dependent, allowing it to change angular margins while keeping both pretrained encoders frozen.

Experiments on ImageNet distribution shifts and ten fine-grained datasets support both the effectiveness of SELOT and its evidence-first interpretation. Under a matched five-dataset control that fixes the views, spectral basis, optimizer, update budget, and fusion rule, structured transport improves over marginal-entropy steering by 1.30 accuracy points, with lower calibration error and fewer harmful changes to initially correct predictions (Sec.~\ref{subsec:ablations}). SELOT improves the accuracy--efficiency trade-off as well, reducing peak memory by 88.4\% and latency by 29.1\% relative to TPT on ImageNet-A with ViT-B/16.

Our primary contributions are summarized as follows:
\begin{itemize}
    \item We identify evidence construction and classifier adaptation as two distinct decisions in episodic VLM TTA: confidence can rank transformed observations, but it does not specify how their potentially conflicting class support should guide a sample-specific classifier update.
    \item Building on spectral latent steering, we introduce a reference-view-anchored view-to-candidate OT objective that represents observation-level correspondence through a single shared low-dimensional steering code.
    \item Through matched objective controls, we show that structured transport improves over marginal-entropy supervision when the views, update space, optimizer, update budget, and fusion rule are fixed. Additional diagnostics connect this improvement to view quality, calibration, prediction transitions, and prototype geometry.
\end{itemize}

\begin{figure*}[htbp]
    \centering
    \includegraphics[width=\textwidth]{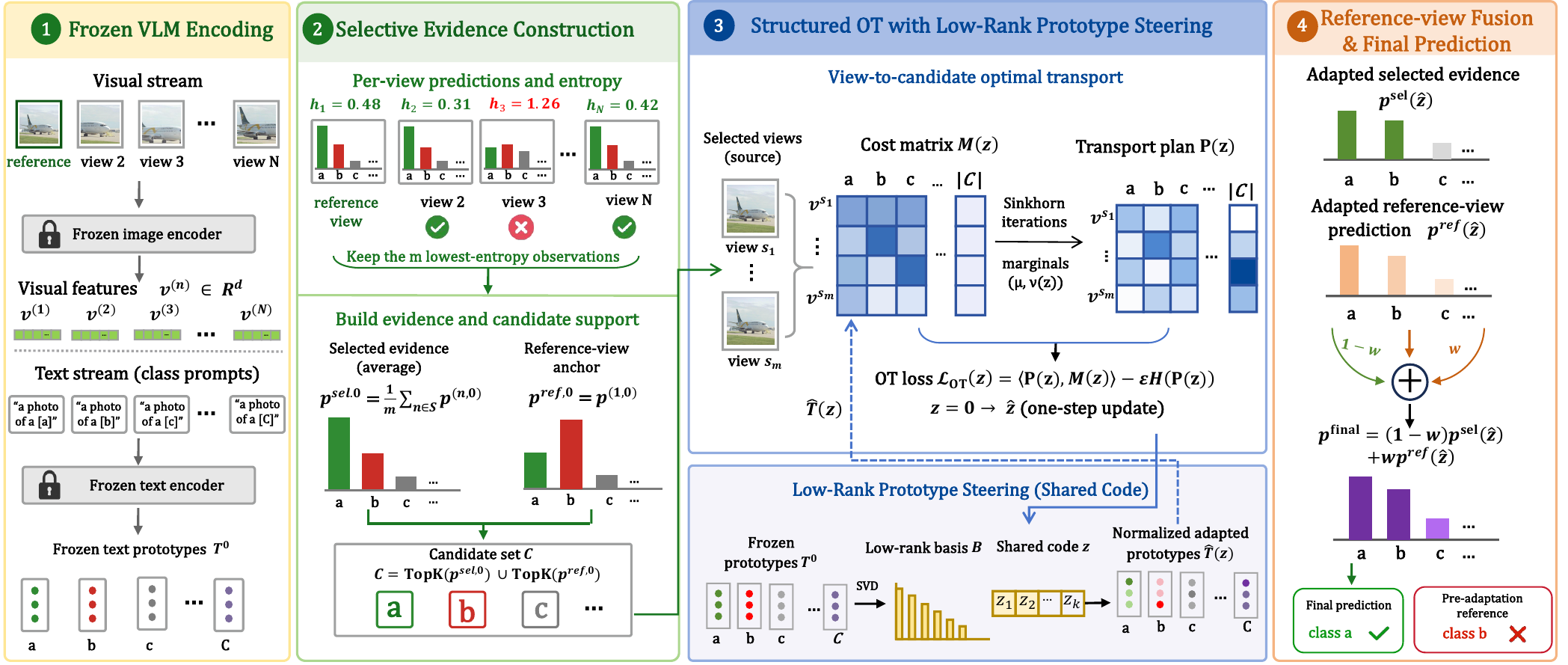}
    \caption{SELOT pipeline. Frozen encoders extract visual features and text prototypes. Selected views and the reference view define candidate support; view-to-candidate OT updates a shared \(k\)-dimensional code, and the adapted predictions are fused.}
    \label{fig:framework}
\end{figure*}

\section{Related Work}
\subsection{Test-Time Adaptation for VLMs}
VLM adaptation methods differ both in \emph{where} they update the model and in \emph{how} they represent evidence from transformed observations. TPT~\cite{shu2022test} and C-TPT~\cite{yoon2024c} update text prompts from confidence-filtered views, with C-TPT additionally targeting calibration. R-TPT~\cite{sheng2025r} replaces aggregate entropy with pointwise entropy and reliability-weighted ensembling, retaining per-view confidence terms but not an explicit view--class coupling. Although these methods update only a small prompt, gradients still pass through the text encoder. TTL~\cite{imam2025test} instead updates LoRA modules in the attention layers. SELOT confines sample-specific optimization to a latent steering code after image features and text prototypes are extracted, keeping both pretrained encoders frozen.

\minisection{View aggregation and test-stream evidence.}
Training-free episodic methods avoid parameter updates but aggregate views. MTA~\cite{zanella2024test} applies robust mean-shift to augmented views of one image. Memory-based methods draw evidence from previous target samples: TDA~\cite{karmanov2024efficient} maintains positive and negative feature caches, while BoostAdapter~\cite{zhang2024boostadapter}, DPE~\cite{zhang2024dpe}, and ECALP~\cite{li2025ecalp} use related online mechanisms. Like MTA, SELOT is episodic and uses only views of the current test sample; our comparison therefore excludes memory-based methods that accumulate evidence across the test stream.

\minisection{Latent-space and spectral adaptation.}
TPS~\cite{sui2025just} learns per-class shifts in the embedding space, avoiding encoder backpropagation but introducing high-dimensional sample-specific variables. STS~\cite{dafnis2025sts} introduced shared low-dimensional steering in an SVD-derived text-prototype subspace, optimized by marginal entropy over selected views. SELOT adopts this parameterization but changes the evidence support and supervision through reference-view-anchored view-to-candidate transport. We instantiate STS-style marginal-entropy supervision as a matched spectral-entropy control, holding the views, basis, optimizer, update budget, and fusion rule fixed across matched comparisons.

\subsection{Optimal Transport}
Optimal transport (OT) compares distributions while retaining the geometry of their support~\cite{peyre2019computational}. Efficient Sinkhorn solvers~\cite{cuturi2013sinkhorn} have enabled its use in self-supervised representation learning~\cite{jing2021self}, distribution alignment~\cite{lee2019hierarchical}, VLM selection~\cite{yi2024bridge}, and multimodal prompt learning~\cite{wang2023tuning,chen2023plot}. AWT~\cite{zhu2024awt} combines augmented visual and textual inputs, entropy-based weighting, and OT to measure cross-modal semantic similarity for VLM transfer. SELOT instead uses OT as a differentiable, sample-specific adaptation objective: each test image induces a compact transport problem whose rows are retained views and whose columns are reference-view-anchored candidate classes, and the plan steers a shared spectral code with frozen encoders throughout adaptation.

\section{Selective Evidence-Guided Low-Rank Optimal Transport}
\label{sec:method}

\subsection{Problem Setup and Method Overview}
\label{subsec:problem-setup}

We consider source-free, episodic TTA for a frozen VLM under distribution shift. At test time, the method receives one unlabeled image \(x\), has no access to source data or previous target samples, and predicts over a closed class set \(\mathcal{Y}=\{1,\ldots,C\}\). The frozen text encoder produces unit-norm class prototypes \(\mathbf{t}_c^0\in\mathbb{R}^d\), collected row-wise in \(\mathbf{T}^0\in\mathbb{R}^{C\times d}\). We construct \(N\) views \(x^{(1)},\ldots,x^{(N)}\), where \(x^{(1)}\) is the deterministically preprocessed \emph{reference view} and the others are stochastic transformations of \(x\). Their frozen, unit-norm image features are \(\mathbf{v}^{(n)}\in\mathbb{R}^d\). With pretrained logit scale \(s>0\), the zero-shot predictions are
\begin{equation}
\boldsymbol{\ell}^{(n,0)}
=s\mathbf{T}^0\mathbf{v}^{(n)},
\qquad
\mathbf{p}^{(n,0)}
=\operatorname{softmax}\!\bigl(\boldsymbol{\ell}^{(n,0)}\bigr).
\label{eq:zero-shot}
\end{equation}
Here, superscript 0 denotes the frozen classifier and \(n\) indexes views. Bold lowercase letters denote vectors, bold uppercase letters denote matrices, and calligraphic letters denote sets.

Transformations vary in usefulness: some expose discriminative content missing from the reference view, while others remove the object or introduce artifacts. SELOT therefore separates \emph{evidence construction}, which selects views and candidate classes, from \emph{adaptation}, which uses that support to update the classifier. As shown in Figure~\ref{fig:framework}, SELOT first fixes reference-view-anchored evidence support (Sec.~\ref{subsec:evidence}), then performs OT-guided low-rank steering followed by reference-view fusion for final prediction (Sec.~\ref{subsec:steering}).

\subsection{Selective Evidence Construction}
\label{subsec:evidence}
Changing the classifier before ranking candidate views risks fitting transformations that remove the object or emphasize spurious content. SELOT therefore builds its evidence with the frozen classifier. Following the dataset-specific view-generation protocol of the unified TTA-VLM benchmark~\cite{sheng2025illusion}, it generates \(N-1\) stochastic transformations, scores every view, the reference view included, by its predictive entropy \(h_n=-\sum_c p_c^{(n,0)}\log p_c^{(n,0)}\), and keeps the \(m=\max\{1,\lfloor\rho N\rfloor\}\) lowest-entropy views in \(\mathcal S\) (\(m=6\) in all experiments). Entropy serves only as a label-free ranking proxy: a selected view is confident, not necessarily correct.

The selected views and the reference view define two prediction branches, which in turn define the candidate classes:
\begin{gather}
\mathbf{p}^{\mathrm{sel},0}=\frac{1}{m}\sum_{n\in\mathcal{S}}\mathbf{p}^{(n,0)},
\qquad
\mathbf{p}^{\mathrm{ref},0}=\mathbf{p}^{(1,0)},
\label{eq:evidence-construction}\\
\mathcal{C}=\operatorname{TopK}\bigl(\mathbf{p}^{\mathrm{sel},0}\bigr)\cup\operatorname{TopK}\bigl(\mathbf{p}^{\mathrm{ref},0}\bigr),
\label{eq:candidates}
\end{gather}
where \(\operatorname{TopK}\) returns the indices of the \(\min(K,C)\) largest entries. The union keeps the classes supported by the reference view while admitting alternatives exposed by transformed views. Both \(\mathcal S\) and \(\mathcal C\) are fixed before adaptation and receive no gradient. This design predicts that low-entropy views are more reliable than random or high-entropy views, and that the union covers more true classes than either branch alone; Secs.~\ref{subsec:ablations} and~\ref{subsec:mechanism} test both predictions.

The reference view is kept rather than selected, and it enters SELOT three times: its top classes form half of the candidate union, its posterior is one factor of the transport target in Eq.~\eqref{eq:target_mass}, and it anchors the output fusion in Eq.~\eqref{eq:fusion}. It is a row of the transport plan only when it is also among the \(m\) lowest-entropy views.

\subsection{Evidence-Guided Low-Rank Steering}
\label{subsec:steering}
\minisection{Compact steering space.}
Adapting unrestricted \(d\)-dimensional prototypes from one unlabeled sample is under-constrained. We instead restrict the update to the leading right singular directions of the frozen prototype matrix, computed once per dataset:
\begin{equation}
\mathbf{T}^0=\mathbf{U}\mathbf{\Sigma}\mathbf{V}^{\top},
\qquad
\mathbf{B}=\mathbf{V}_{[:,1:k]}\in\mathbb{R}^{d\times k}.
\label{eq:spectral-basis}
\end{equation}
The rank \(k\) is chosen without labels by the Gavish--Donoho threshold~\cite{gavish2014optimal}, which keeps the singular values that rise clearly above the noise level estimated by their median (Appendix~\ref{sec:supp_spectral}); on ImageNet-A it keeps 34 of 200 directions. A shared code \(\mathbf{z}\in\mathbb{R}^k\) then moves every prototype along this basis and renormalizes it:
\begin{equation}
\hat{\mathbf{t}}_c(\mathbf{z})
=\frac{\mathbf{t}_c^0+\mathbf{B}\mathbf{z}}
{\|\mathbf{t}_c^0+\mathbf{B}\mathbf{z}\|_2}.
\label{eq:normalized-steering}
\end{equation}
Recomputing the posteriors with these prototypes gives \(\mathbf p^{(n)}(\mathbf z)\), \(\mathbf p^{\mathrm{sel}}(\mathbf z)\), and \(\mathbf p^{\mathrm{ref}}(\mathbf z)\); at \(\mathbf z=\mathbf0\) they reduce to the frozen predictions.

\minisection{Why shared steering is expressive.}
Normalization is essential to the expressivity of a shared displacement. Without it, adding the same vector to every prototype cancels from all pairwise margins. With normalization, the displacement \(\mathbf B\mathbf z\) is projected through the class-dependent tangent projector \(\mathbf I-\mathbf t_c^0{\mathbf t_c^0}^{\top}\), producing different angular motions and margin changes across classes. Appendix~\ref{sec:supp_geometry} gives the cancellation proof, first-order expansion, and Jacobian; Sec.~\ref{subsec:mechanism} compares the first-order prediction with the measured margin changes.

\minisection{Why transport.}
Marginal entropy averages the retained-view posteriors before it supervises the update, so it cannot tell which view supports which class. Once \(\mathcal S\) and \(\mathcal C\) are fixed, we ask four things of the objective: (R1) keep the correspondence between each retained view and the classes it supports; (R2) give every retained view the same total influence; (R3) make the aggregate support over candidates match a target that reflects both branches; and (R4) be differentiable in \(\mathbf z\). Marginal entropy violates R1. Pointwise entropy meets R1 and R2 but not R3, because each view reinforces its own top class. Per-view cross-entropy to a shared target meets R3 only by pulling every view toward the same distribution, which gives up R1. The independent coupling has the right marginals but ignores view--class compatibility, and hard voting violates R4. Entropic OT meets all four: its plan is indexed by view and class and priced by compatibility (R1), its two marginals enforce R2 and R3, and its Sinkhorn solution is differentiable (R4). Sec.~\ref{subsec:ablations} compares the alternatives that can be run in the same update space; pointwise entropy and hard voting were not run as matched controls.

\minisection{Transport problem.}
Each selected view carries source mass \(\mu_n=1/m\), and each candidate receives fixed target mass from the frozen branches in proportion to their agreement:
\begin{equation}\label{eq:target_mass}
\nu_c=
\frac{p^{\mathrm{sel},0}_c\,p^{\mathrm{ref},0}_c}
{\sum_{j\in\mathcal{C}}p^{\mathrm{sel},0}_j\,p^{\mathrm{ref},0}_j},
\qquad c\in\mathcal C.
\end{equation}
Like \(\mathcal S\) and \(\mathcal C\), \(\boldsymbol\nu\) is fixed before adaptation and receives no gradient. Moving mass from view \(n\) to class \(c\) costs \(M_{n,c}(\mathbf z)=-\log p^{(n)}_c(\mathbf z)\), the cross-entropy of that view for that class. SELOT minimizes the entropic transport cost over all plans with these fixed marginals,
\begin{equation}\label{eq:ot_loss}
\mathcal{L}_{\mathrm{OT}}(\mathbf{z})
=\min_{\mathbf{P}\in\Pi(\boldsymbol{\mu},\boldsymbol{\nu})}
\langle\mathbf{P},\mathbf{M}(\mathbf{z})\rangle-\varepsilon H(\mathbf{P}),
\end{equation}
where \(\Pi(\boldsymbol\mu,\boldsymbol\nu)\) contains the nonnegative \(m\times|\mathcal C|\) matrices with row sums \(\boldsymbol\mu\) and column sums \(\boldsymbol\nu\), and \(H\) is the Shannon entropy of the plan. The product target favors classes backed by both branches, so it can side with a confident reference view against the majority of selected views; the same property is its failure mode when the reference view is confidently wrong (Appendix~\ref{sec:supp_reference_failure}).

\minisection{What the plan supervises.}
The row marginal gives every view the same weight, and the column marginal fixes the support each candidate receives at \(\nu_c\). Views must therefore share mass according to compatibility instead of each reinforcing its own top class. For the resulting plan, let \(\mathbf q_n=\mathbf P_{n,\cdot}/\mu_n\), which sums to one; the transport term then reads
\begin{equation}\label{eq:soft_label}
\langle\mathbf P,\mathbf M(\mathbf z)\rangle
=\sum_{n\in\mathcal S}\mu_n\sum_{c\in\mathcal C}
q_{n,c}\bigl(-\log p_c^{(n)}(\mathbf z)\bigr),
\end{equation}
a soft-label cross-entropy in which every view receives its own label \(\mathbf q_n\) rather than one label shared by all views. Appendix~\ref{sec:supp_ot_design} details the role of each marginal and works through a two-view example.

\minisection{Optimization and prediction.}
The inner problem is solved by ten unrolled Sinkhorn iterations (\(\varepsilon=0.1\)) for fixed marginals \((\boldsymbol\mu,\boldsymbol\nu)\); gradients reach \(\mathbf z\) through the transport cost \(\mathbf M(\mathbf z)\) and the unrolled Sinkhorn plan \(\mathbf P(\mathbf z)\), but never enter either encoder. Starting from \(\mathbf z=\mathbf0\), SELOT takes a single AdamW step with learning rate \(\eta\), which moves each coordinate by about \(\eta\) against its gradient (Appendix~\ref{sec:supp_geometry}). The final prediction fuses the two adapted branches,
\begin{equation}\label{eq:fusion}
\mathbf{p}^{\mathrm{final}}
=(1-w)\,\mathbf{p}^{\mathrm{sel}}(\hat{\mathbf{z}})
+w\,\mathbf{p}^{\mathrm{ref}}(\hat{\mathbf{z}}),
\end{equation}
where the reference branch serves as a conservative anchor: it limits harmful changes to initially correct predictions and tempers the overconfidence of the selected views (Sec.~\ref{subsec:ablations}). In total, SELOT needs \(N\) image-encoder forwards, no encoder backward pass, and \(k\) sample-specific coordinates.

\section{Experiments}
\label{sec:experiments}

The experiments address four research questions. \textbf{RQ1:} How does the
complete system compare with existing episodic TTA methods in accuracy and
efficiency (Sec.~\ref{subsec:main-results})? \textbf{RQ2:} Can predictive
entropy rank view quality without labels (Sec.~\ref{subsec:ablations})?
\textbf{RQ3:} After fixing the
evidence and update space, is the gain specific to transport rather than a
matched factorized or per-view objective (Sec.~\ref{subsec:ablations})? \textbf{RQ4:} Do the observed updates agree with the proposed geometric
and transport interpretations under the one-step setting
(Sec.~\ref{subsec:mechanism})?
\begin{table*}[t]
\centering
\footnotesize
\resizebox{\textwidth}{!}{%
\begin{tabular}{@{}l l c c c c c c c@{}}
\toprule
\textbf{Method} & \textbf{Venue} & \textbf{ImageNet} & \textbf{A} & \textbf{V2} & \textbf{R} & \textbf{Sketch} & \textbf{Average} & \textbf{OOD Average} \\
\midrule
\rowcolor{lightergray}
\multicolumn{9}{c}{\textbf{\texttt{CLIP-ResNet50}}} \\
\midrule
CLIP & ICML 2021 & 58.15 & 21.84 & 51.52 & 56.09 & 33.34 & 44.19 & 40.70 \\
\midrule
TPT & NeurIPS 2022 & \underline{60.74} & 26.45 & \textbf{54.85} & \textbf{58.97} & 35.05 & 47.21 & 43.83 \\
C-TPT & ICLR 2024 & 60.38 & 24.07 & 54.27 & 57.76 & 34.73 & 46.24 & 42.71 \\
RLCF & ICLR 2024 & 60.22 & \underline{28.94} & 54.28 & \underline{58.48} & 34.97 & \underline{47.38} & \underline{44.17} \\
MTA & CVPR 2024 & 60.39 & 27.76 & 54.20 & 58.40 & 35.18 & 47.19 & 43.89 \\
ZERO~\cite{farina2024zero} & NeurIPS 2024 & 60.36 & \underline{29.87} & 54.50 & 57.84 & 34.76 & \underline{47.47} & \underline{44.24} \\
TPS & WACV 2025 & 59.96 & 28.11 & 53.82 & 58.34 & 34.92 & 47.03 & 43.80 \\
R-TPT & CVPR 2025 & \textbf{60.81} & 27.95 & \underline{54.64} & 57.71 & 34.01 & 47.02 & 43.58 \\
A-TPT & ICLR 2026 & 58.44 & 21.66 & 51.48 & 55.78 & 33.37 & 44.14 & 40.57 \\
\midrule
SELOT & Ours & 60.28{\tiny$\pm$0.10} & \textbf{30.89}{\tiny$\pm$0.05} & 54.09{\tiny$\pm$0.25} & 58.42{\tiny$\pm$0.11} & \textbf{35.52}{\tiny$\pm$0.06} & \textbf{47.84}{\tiny$\pm$0.04} & \textbf{44.73}{\tiny$\pm$0.05} \\
\midrule
\rowcolor{lightergray}
\multicolumn{9}{c}{\textbf{\texttt{CLIP-ViT-B/16}}} \\
\midrule
CLIP & ICML 2021 & 66.72 & 47.80 & 60.84 & 73.99 & 46.15 & 59.10 & 57.20 \\
\midrule
TPT & NeurIPS 2022 & 68.94 & 54.75 & 63.38 & \underline{77.13} & 47.92 & 62.42 & 60.80 \\
C-TPT & ICLR 2024 & 68.52 & 51.35 & 62.60 & 75.87 & 47.48 & 61.16 & 59.33 \\
RLCF & ICLR 2024 & 68.56 & 57.39 & 63.02 & 77.08 & 47.98 & 62.81 & 61.37 \\
MTA & CVPR 2024 & \underline{69.24} & 57.03 & 63.60 & 77.00 & 48.48 & 63.07 & 61.53 \\
ZERO & NeurIPS 2024 & 69.28 & \underline{59.77} & \textbf{64.16} & \underline{77.38} & \textbf{48.59} & \underline{63.84} & \underline{62.48} \\
TPS & WACV 2025 & 68.83 & \underline{58.19} & 63.68 & 76.98 & 48.24 & \underline{63.18} & \underline{61.77} \\
R-TPT & CVPR 2025 & \textbf{69.37} & 57.72 & \underline{63.98} & 76.93 & 47.75 & 63.15 & 61.60 \\
A-TPT & ICLR 2026 & 67.70 & 50.39 & 60.90 & 74.87 & 46.09 & 59.99 & 58.06 \\
\midrule
SELOT & Ours & 69.17{\tiny$\pm$0.02} & \textbf{60.14}{\tiny$\pm$0.13} & \underline{64.03}{\tiny$\pm$0.12} & \textbf{77.44}{\tiny$\pm$0.05} & \underline{48.53}{\tiny$\pm$0.07} & \textbf{63.86}{\tiny$\pm$0.07} & \textbf{62.53}{\tiny$\pm$0.08} \\
\bottomrule
\end{tabular}%
}
\caption{Accuracy (\%) on ImageNet and its distribution shifts.
A-TPT is our reproduction. Other baselines follow the unified benchmark. SELOT is mean \(\pm\) sample
standard deviation over three seeds. Bold and underline mark the best and
second-best result per backbone.}
\label{tab:tta_vlm_imagenet_related}
\end{table*}

\subsection{Experimental Setup}
\label{subsec:setup}
\minisection{Benchmarks.} We evaluate two complementary forms of generalization. ImageNet-A~\cite{hendrycks2021natural}, ImageNet-V2~\cite{recht2019imagenet}, ImageNet-R~\cite{hendrycks2021many}, and ImageNet-Sketch~\cite{wang2019learning} measure robustness to natural distribution shifts from ImageNet~\cite{deng2009imagenet}. Ten additional datasets measure transfer to fine-grained and domain-specific recognition: Caltech101~\cite{fei2004learning}, Pets~\cite{parkhi2012cats}, Cars~\cite{krause20133d}, Flowers~\cite{nilsback2008automated}, Food101~\cite{bossard2014food}, Aircraft~\cite{maji2013fine}, SUN397~\cite{xiao2010sun}, DTD~\cite{cimpoi2014describing}, EuroSAT~\cite{helber2019eurosat}, and UCF101~\cite{soomro2012ucf101}.

\begin{table}[t]
\centering
\footnotesize
\setlength{\tabcolsep}{2.5pt}
\resizebox{\columnwidth}{!}{%
\begin{tabular}{@{}lcccc@{}}
\toprule
\textbf{Method} & \textbf{Avg. Params} & \textbf{Time (ms)} & \textbf{Mem. (MiB)} & \textbf{Acc. (\%)} \\
\midrule
CLIP & 0 & 4.9{\tiny$\pm$0.1} & 808 & 47.80 \\
TPT & 2.0K & 194.1{\tiny$\pm$0.3} & 14800 & 54.75 \\
C-TPT & 2.0K & 194.9{\tiny$\pm$0.7} & 14800 & 51.35 \\
MTA & 0 & 54.2{\tiny$\pm$0.4} & 1708 & 57.03 \\
TPS & 156.7K & 28.9{\tiny$\pm$0.5} & 927 & 58.19 \\
R-TPT & 2.0K & 259.0{\tiny$\pm$2.2} & 14800 & 57.72 \\
A-TPT & 2.0K & 195.5{\tiny$\pm$0.6} & 14800 & 50.39 \\
\midrule
\rowcolor{lightergray}
\textbf{SELOT} & 44.2 & 137.6{\tiny$\pm$0.7} & 1720 & \textbf{60.14} \\
\rowcolor{lightergray}
\textit{vs. TPT} & \textcolor{gray}{$\downarrow$ 97.8\%} & \textcolor{gray}{$\downarrow$ 29.1\%} & \textcolor{gray}{$\downarrow$ 88.4\%} & \textcolor{gray}{$\uparrow$ 5.39} \\
\bottomrule
\end{tabular}%
}
\caption{ImageNet resource profile and ImageNet-A accuracy for ViT-B/16. Time is mean
\(\pm\) standard deviation over five runs. Parameter counts are averaged over
the 15 datasets; TPS optimizes \(C\times512\) coordinates, whereas SELOT
optimizes \(k\). TTA methods use 64 views and CLIP
uses one.}
\label{tab:efficiency}
\end{table}

\begin{table*}[t]
\centering
\footnotesize
\setlength{\tabcolsep}{3.0pt}
\resizebox{\textwidth}{!}{%
\begin{tabular}{@{}l c c c c c c c c c c c@{}}
\toprule
\textbf{Method} & \textbf{Caltech101} & \textbf{Pets} & \textbf{Cars} & \textbf{Flowers} & \textbf{Food101} & \textbf{Aircraft} & \textbf{SUN397} & \textbf{DTD} & \textbf{EuroSAT} & \textbf{UCF101} & \textbf{Average} \\
\midrule
\rowcolor{lightergray}
\multicolumn{12}{c}{\textbf{\texttt{CLIP-ResNet50}}} \\
\midrule
CLIP & 85.88 & 83.62 & 55.75 & 61.67 & 73.96 & 15.69 & 58.82 & 40.43 & 23.68 & 58.90 & 55.84 \\
\midrule
TPT & \underline{87.91} & \underline{84.68} & 58.39 & 62.08 & \textbf{75.03} & 17.16 & \textbf{61.31} & \underline{42.43} & 28.41 & 60.64 & \underline{57.80} \\
C-TPT & 87.75 & 83.57 & 56.52 & \underline{64.80} & 74.87 & 16.77 & 60.78 & 41.49 & 26.98 & 60.14 & 57.37 \\
RLCF & \textbf{88.15} & 82.77 & 57.87 & 59.16 & 74.30 & 17.16 & 60.56 & \textbf{42.61} & 27.23 & \textbf{60.93} & 57.07 \\
MTA & 87.30 & \textbf{84.82} & 58.59 & 61.02 & 74.28 & \textbf{18.06} & 60.74 & 40.31 & 22.53 & 60.59 & 56.82 \\
ZERO & 86.37 & 83.97 & 58.08 & 58.79 & 72.22 & 17.52 & 60.42 & 39.07 & 22.05 & 59.08 & 55.76 \\
TPS & 86.69 & 84.41 & \underline{58.69} & 61.55 & 74.37 & 17.16 & 60.36 & 40.43 & 24.30 & 60.61 & 56.86 \\
R-TPT & 86.33 & 84.08 & 57.87 & 61.35 & 73.44 & 17.61 & 60.58 & 41.55 & 21.40 & 59.50 & 56.37 \\
A-TPT & 86.57 & 83.48 & 57.08 & \textbf{64.89} & 74.10 & 14.58 & 60.46 & 40.90 & \underline{32.14} & 60.24 & 57.44 \\
\midrule
SELOT & $87.22{\pm}0.04$ & $83.27{\pm}0.05$ & $\mathbf{59.71{\pm}0.09}$ & $63.05{\pm}0.12$ & $\mathbf{76.45{\pm}0.04}$ & $\mathbf{18.96{\pm}0.11}$ & $\mathbf{62.15{\pm}0.06}$ & $41.82{\pm}0.10$ & $\underline{26.54\pm0.18}$ & $\underline{60.77{\pm}0.08}$ & $\mathbf{57.99{\pm}0.04}$ \\
\midrule
\rowcolor{lightergray}
\multicolumn{12}{c}{\textbf{\texttt{CLIP-ViT-B/16}}} \\
\midrule
CLIP & 94.00 & \underline{88.25} & 65.51 & 67.40 & 83.64 & 23.91 & 62.56 & 44.39 & 42.22 & 65.24 & 63.71 \\
\midrule
TPT & 94.24 & 87.22 & 66.24 & 68.62 & \underline{84.66} & 23.55 & 65.45 & \textbf{47.04} & 43.04 & \textbf{68.41} & 64.85 \\
C-TPT & 93.71 & 88.14 & 65.71 & \textbf{69.43} & 83.17 & 23.94 & 64.58 & 45.27 & 42.47 & 64.97 & 64.14 \\
RLCF & \textbf{94.44} & 86.97 & 66.41 & 68.29 & 84.22 & 22.26 & 65.27 & 46.04 & 43.47 & 66.96 & 64.43 \\
MTA & \underline{94.40} & 87.90 & \underline{67.49} & 67.72 & 84.45 & \underline{24.84} & 65.28 & 46.28 & 42.46 & 67.80 & \underline{64.86} \\
ZERO & 94.00 & 87.33 & 67.03 & 67.44 & 83.78 & 24.81 & \textbf{65.59} & 45.39 & 37.28 & 66.53 & 63.92 \\
TPS & 94.16 & 87.44 & 67.21 & 67.64 & 84.40 & 24.78 & 64.68 & 46.04 & 42.56 & 67.46 & 64.64 \\
R-TPT & 93.91 & 86.73 & 66.67 & 69.02 & 84.28 & 24.03 & \underline{65.50} & 46.16 & 34.93 & 67.35 & 63.86 \\
A-TPT & 93.87 & \textbf{88.33} & 65.78 & \underline{69.22} & 83.64 & 23.76 & \textbf{66.04} & 45.51 & \underline{44.06} & 66.16 & 64.64 \\
\midrule
SELOT & 94.02{\tiny$\pm$0.22} & 87.29{\tiny$\pm$0.21} & \textbf{67.84}{\tiny$\pm$0.22} & 66.52{\tiny$\pm$0.10} & \textbf{85.73}{\tiny$\pm$0.10} & \textbf{24.88}{\tiny$\pm$0.47} & 65.02{\tiny$\pm$0.08} & \underline{46.38}{\tiny$\pm$0.24} & \textbf{44.42}{\tiny$\pm$0.16} & \underline{67.86}{\tiny$\pm$0.22} & \textbf{65.00}{\tiny$\pm$0.08} \\
\bottomrule
\end{tabular}%
}
\caption{Accuracy (\%) on ten fine-grained and domain-specific datasets. SELOT reports mean \(\pm\) sample standard deviation over three seeds. Bold and underline mark the best and second-best result per backbone.}
\label{tab:tta_vlm_finegrained}
\end{table*}

\minisection{Baselines and protocol.} We compare with CLIP zero-shot,
TPT~\cite{shu2022test}, C-TPT~\cite{yoon2024c}, RLCF~\cite{zhao2024rlcf},
MTA~\cite{zanella2024test}, TPS~\cite{sui2025just},
R-TPT~\cite{sheng2025r}, and A-TPT~\cite{ahamed2026atpt}. Unless otherwise noted, evaluations use the single prompt template ``a photo of a [CLASS].'' and operate episodically, resetting sample-specific state for every image without using previous target samples. We reproduce A-TPT locally and take the other baselines from the unified TTA-VLM
benchmark~\cite{sheng2025illusion}; SELOT follows its dataset-specific
preprocessing, view construction, and evaluation splits for all experiments.

\minisection{Implementation details.} SELOT uses standard ResNet-50 and
ViT-B/16 visual encoders. Each episodic batch contains one deterministic
resize-and-center-crop reference view and 63 stochastic views from the
dataset-specific benchmark transformation. Unless otherwise stated, we use one shared configuration across datasets and backbones: \(\rho=0.10\), \(w=0.35\), \(K=16\), automatic Gavish--Donoho rank selection, the fixed product target \(\boldsymbol\nu\), one AdamW step with \(\eta=0.005\), and 10 Sinkhorn iterations with \(\varepsilon=0.1\) (Table~\ref{tab:supp_config}). Accuracy evaluations ran on eight-GPU H20 nodes, while per-sample latency and peak memory in Table~\ref{tab:efficiency} were profiled on a single NVIDIA RTX 5090 (32\,GB) repeated five times.

\minisection{Evaluation protocol.} SELOT variants and local controls use
seeds 42, 43, and 44; matched comparisons reuse the same split and cached
views. Random-\(m\) is estimated from 20 draws per seed. Additional
derivations, specifications, and diagnostics are provided in the
appendix.

\minisection{Metrics.} We report top-1 accuracy, 15-bin Expected
Calibration Error (ECE), and Negative Log-Likelihood (NLL) without
method-specific temperature scaling. Correction is the fraction of
reference-wrong samples changed to correct, whereas harm is the fraction of
reference-correct samples changed to wrong.
Efficiency metrics are per-sample latency, peak GPU memory, and the number of sample-specific optimized parameters during episodic adaptation.

\subsection{Main Results: Effectiveness and Efficiency}
\label{subsec:main-results}

\minisection{Generalization on ImageNet variants.}
Table~\ref{tab:tta_vlm_imagenet_related} evaluates natural distribution shifts. SELOT achieves the highest overall and OOD averages among the listed methods on both backbones: 63.86\% and 62.53\% with ViT-B/16, and 47.84\% and 44.73\% with ResNet-50. On ViT-B/16, ZERO leads ImageNet-V2 and Sketch, while SELOT leads ImageNet-A and ImageNet-R; SELOT also leads ImageNet-A and Sketch on ResNet-50. The largest gains over zero-shot CLIP occur on ImageNet-A (\(+9.05\) and \(+12.34\) points), consistent with transformed views recovering content missed by the reference prediction; the correction rates in Sec.~\ref{subsec:ablations} examine this interpretation. On the other four datasets the gains range from 2.1 to 3.5 points.

\minisection{Fine-grained recognition.}
Across the ten datasets in Table~\ref{tab:tta_vlm_finegrained}, SELOT leads the average on both backbones under the same protocol, reaching 57.99\% for ResNet-50 and 65.00\% for ViT-B/16. It ranks first or second on seven datasets for ResNet-50 and six for ViT-B/16, with the strongest gains on Cars, Food101, Aircraft, and EuroSAT.

\minisection{Accuracy--efficiency trade-off.}
Table~\ref{tab:efficiency} reports per-sample cost on ImageNet with
ViT-B/16. Across the evaluated datasets, automatic rank selection optimizes
44.2 sample-specific coefficients on average
(Appendix~\ref{sec:supp_spectral}). Relative to TPT, SELOT reduces peak
memory by 88.4\% and latency by 29.1\% because no backward graph passes
through either encoder. TPS remains faster and
uses less memory, whereas SELOT achieves higher accuracy in this comparison.
\begin{table*}[t]
\centering
\footnotesize
\setlength{\tabcolsep}{0pt}
\renewcommand{\arraystretch}{0.98}
\resizebox{0.98\textwidth}{!}{%
\begin{tabular}{@{}
  l@{\hspace{5pt}}c@{\hspace{5pt}}c
  @{\hspace{26pt}}
  l@{\hspace{3pt}}c@{\hspace{3pt}}c@{\hspace{3pt}}c@{\hspace{3pt}}c@{\hspace{3pt}}c
  @{}}
\toprule
\multicolumn{3}{@{}c@{\hspace{26pt}}}{\textbf{(a) Component ablation}} &
\multicolumn{6}{c@{}}{\textbf{(b) Evidence and adaptation behavior}} \\
\midrule
\textbf{Variant} & \textbf{Avg. \(\uparrow\)} & \textbf{\(\Delta\)} &
\textbf{Variant} & \textbf{Acc. \(\uparrow\)} &
\textbf{ECE \(\downarrow\)} & \textbf{NLL \(\downarrow\)} &
\textbf{Corr. \(\uparrow\)} & \textbf{Harm \(\downarrow\)} \\
\midrule
\textbf{SELOT (full)} & \textbf{63.86} & -- &
\textbf{SELOT (full)} & \textbf{68.80}{\tiny$\pm$0.07} &
\textbf{0.046}{\tiny$\pm$0.002} & \textbf{1.060}{\tiny$\pm$0.009} &
29.3{\tiny$\pm$0.2} & 8.3{\tiny$\pm$0.2} \\
\quad w/o reference fusion & 62.27 & $-$1.59 &
SELOT w/o reference fusion & 68.05{\tiny$\pm$0.09} & 0.052{\tiny$\pm$0.002} &
1.082{\tiny$\pm$0.010} & \textbf{30.2}{\tiny$\pm$0.3} & 11.1{\tiny$\pm$0.2} \\
\quad w/o low-rank constraint & 61.64 & $-$2.22 &
Matched spectral entropy & 67.65{\tiny$\pm$0.09} & 0.055{\tiny$\pm$0.002} &
1.095{\tiny$\pm$0.010} & 28.5{\tiny$\pm$0.3} & 9.1{\tiny$\pm$0.2} \\
\quad w/o structured OT & 62.56 & $-$1.30 &
Selected inference & 67.15{\tiny$\pm$0.11} & 0.055{\tiny$\pm$0.003} &
1.125{\tiny$\pm$0.012} & 26.9{\tiny$\pm$0.3} & \textbf{7.3}{\tiny$\pm$0.3} \\
\midrule
CLIP zero-shot & 59.10 & $-$4.76 &
Reference-view CLIP & 60.90 & 0.051 & 1.210 & 0.0 & 0.0 \\
\bottomrule
\end{tabular}%
}
\caption{Component attribution and adaptation behavior (ViT-B/16). (a) Five-dataset average (ImageNet, A, V2, R, Sketch) and change from SELOT. (b) ImageNet-A/R accuracy, calibration, and transitions (mean \(\pm\) std over 3 seeds); matched spectral entropy changes only the objective.}
\label{tab:ablation_diagnostics}
\end{table*}
\subsection{Evidence Construction and Adaptation Analysis}
\label{subsec:ablations}

\begin{figure}[t]
  \centering
  \includegraphics[width=\columnwidth]{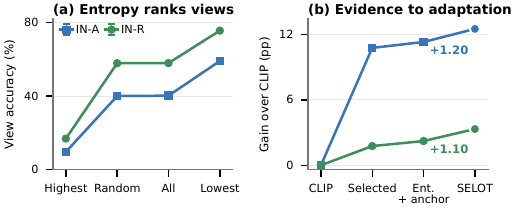}
  \caption{Evidence quality and adaptation progression. (a) Mean
  individual-view accuracy by entropy subset (offline diagnostic). (b) Gain over reference-view CLIP after selected
  inference, matched spectral-entropy steering, and SELOT (mean \(\pm\) std over seeds 42--44).}
  \label{fig:evidence_attribution}
\end{figure}

\minisection{Entropy as a view-ranking proxy.}
Figure~\ref{fig:evidence_attribution}(a) shows that lower-entropy transformations are substantially more accurate on average than randomly selected, all, or high-entropy transformations. This supports predictive entropy as a label-free ranking proxy. Selected views still include errors, so confidence ranks views without certifying them.

\minisection{Evidence and objective attribution.}
Figure~\ref{fig:evidence_attribution}(b) shows the following ordering on ImageNet-A/R: selected inference improves over reference-view CLIP, matched spectral-entropy steering adds a smaller gain, and SELOT further improves over the matched objective by 1.20 and 1.10 points, respectively. Under the same three-seed protocol, panel (a) of Table~\ref{tab:ablation_diagnostics} reports a 1.30-point five-dataset average gain over matched spectral entropy.

\minisection{Why optimal transport?}
Table~\ref{tab:ot_necessity} separates transport from the product target,
candidate support, and per-view supervision. Replacing the optimized plan by the factorized coupling
\(P^{\mathrm{ind}}=\boldsymbol{\mu}\boldsymbol{\nu}^{\top}\) reduces the
five-dataset average by 0.95 points, although it uses the same marginals,
cost, entropy term, and all non-objective components. Cost-only per-view CE to the same target marginal is
weaker still, and replacing the agreement-biased target with a uniform target produces the largest drop. These
matched controls indicate that the gain is not explained solely by candidate
restriction, agreement-biased targets, or applying supervision separately to
each view.

\begin{table}[t]
\centering
\footnotesize
\setlength{\tabcolsep}{2.5pt}
\begin{tabular}{@{}p{0.64\columnwidth}cc@{}}
\toprule
\textbf{Matched objective} & \textbf{Avg.} & \(\boldsymbol{\Delta}\) \\
\midrule
\textbf{SELOT (differentiable OT)} & \textbf{63.86} & -- \\
Independent coupling \(P^{\rm ind}=\boldsymbol\mu\boldsymbol\nu^\top\) & 62.91 & $-$0.95 \\
Per-view CE to the same \(\nu\) & 62.74 & $-$1.12 \\
OT with uniform target & 62.21 & $-$1.65 \\
\bottomrule
\end{tabular}
\caption{Average accuracy over ImageNet, ImageNet-A, ImageNet-V2,
ImageNet-R, and ImageNet-Sketch (ViT-B/16) under strict matched-objective
controls. All non-objective components are fixed; paired confidence intervals
are reported in the appendix.}
\label{tab:ot_necessity}
\end{table}

\minisection{Calibration, correction, and harm.}
Panel (b) of Table~\ref{tab:ablation_diagnostics} tests whether the objective-level gain follows only from more aggressive confidence sharpening. Averaged over ImageNet-A/R, SELOT obtains lower ECE and NLL than the matched spectral-entropy control, retains comparable correction of reference-view errors, and reduces harmful changes to reference-view-correct predictions. These transition patterns support the interpretation that structured view-to-candidate evidence changes how retained views steer the classifier, rather than merely sharpening its output.

\minisection{Effect of reference-view fusion.}
The first two rows of panel (b) in Table~\ref{tab:ablation_diagnostics} isolate
the correction--harm trade-off of reference-view fusion under the same OT objective.
Removing reference fusion yields slightly more corrections on average
(30.2\% versus 29.3\%) but substantially more harmful changes
(11.1\% versus 8.3\%), accompanied by worse accuracy, ECE, and NLL.
This supports the role of reference-view fusion as a conservative output control that is
complementary to the change in adaptation objective within SELOT.

\subsection{Mechanism and Qualitative Analysis}
\label{subsec:mechanism}

\minisection{Local geometry of shared steering.}
Across the audited ImageNet-A/R samples (Appendix~\ref{sec:supp_geometry}), the first-order normalized-margin prediction (Sec.~\ref{subsec:steering}) closely tracks finite-step behavior: it achieves Spearman correlation \(\approx 1.0\) with measured margin changes, agrees in direction on \(\approx 99.9\%\) of cases, and discriminates boundary crossings (AUROC 0.956--0.983), whereas unnormalized translation leaves only a float32-scale residual.

\minisection{Spectral parameterization.}
The prototype spectra (Appendix~\ref{sec:supp_spectral}) decay rapidly on ImageNet-A and ImageNet-R: automatic rank selection retains 86.4\% and 89.2\% of energy with 34 and 39 components, respectively. Combined with the 2.22-point low-rank ablation in Table~\ref{tab:ablation_diagnostics}(a), this supports the subspace as a compact regularization prior.

\minisection{Candidate-support audit.}
In a three-seed ImageNet-R audit (ViT-B/16), the union of the two top-16 sets covers the true class for 97.76\% of samples (vs.\ 96.20\% reference and 96.40\% selected-view top-16 recall), averaging 19.65 classes due to overlap; only 2.24\% of samples lack direct target support.

\begin{figure}[t]
\centering
\includegraphics[width=\columnwidth]{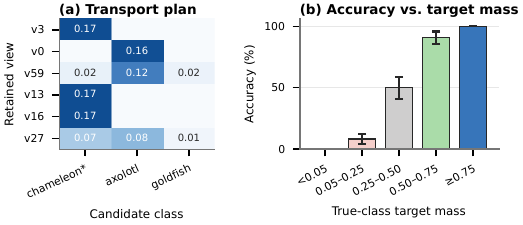}
\caption{OT structure on ImageNet-R. (a) Representative transport plan
over active candidates; the asterisk marks the true class.
(b) Accuracy across true-class target-mass bins.}
\label{fig:ot_combined}
\end{figure}

\minisection{Observable structure of the transport plan.}
Figure~\ref{fig:ot_combined}(a) shows how individual retained views allocate mass across active candidate classes. In the example shown, the reference prediction is wrong, yet compatible views route mass toward the true class. Figure~\ref{fig:ot_combined}(b) shows higher accuracy at larger target mass assigned to the true class (Appendix~\ref{sec:supp_transport_diagnostics}).
\section{Conclusion}
\label{sec:conclusion}

We introduced SELOT, which separates evidence construction from classifier adaptation: it combines entropy-based view selection, reference-anchored candidate support, and view-to-candidate OT through a compact spectral code with frozen encoders. Matched controls show that structured transport outperforms marginal-entropy steering in accuracy, calibration, and harm reduction, underscoring that episodic TTA should evaluate evidence quality and adaptation behavior separately.

\minisection{Limitations and future work.}
SELOT targets episodic, single-sample, closed-set adaptation with a fixed view budget; its geometric analysis is local to one-step updates, and its agreement-biased target can suppress a correct transformed alternative when the reference view is confidently wrong (Appendix~\ref{sec:supp_reference_failure}).

\section*{Acknowledgments}

This work was supported by Beijing Natural Science Foundation (JQ24019).
This work was supported in part by the National Natural Science Foundation
of China (No. 62576047, U26A20175). This work is being sponsored by
CIPS-SMP-Zhipu Large Model Fund (No. CIPS-SMP20250313) and supported by
the Open Project Program of State Key Laboratory of CNS/ATM
(No. 2026A06).

\bibliography{custom}

\appendix

\section{Appendix Scope}
\label{sec:supp_scope}

These appendices follow the notation and final method definition of the main
paper.  Appendix~\ref{sec:supp_reproducibility} specifies the complete
episodic protocol and gradient path; Appendix~\ref{sec:supp_geometry} derives
the geometry of normalized shared steering and the first AdamW step;
Appendix~\ref{sec:supp_ot_controls} isolates the transport objective;
Appendix~\ref{sec:supp_ot_design} details its design with a worked example;
Appendix~\ref{sec:supp_mechanism} reports held-out mechanism experiments on
prototype geometry and selective updates;
Appendix~\ref{sec:supp_spectral} details the spectral bottleneck;
Appendix~\ref{sec:supp_transport_diagnostics} audits candidate support and
transport behavior; Appendix~\ref{sec:supp_reference_failure} decomposes
reference-view failures; and Appendix~\ref{sec:supp_dataset_efficiency}
records dataset and efficiency details.

\section{Complete Reproducibility Specification}
\label{sec:supp_reproducibility}

\subsection{Episodic Inference Procedure}
For every test image, sample-specific state is reset and the following steps
are executed independently.
\begin{enumerate}
    \item Construct one deterministic resize-and-center-crop reference view
    and 63 stochastic views using the dataset-specific unified-benchmark
    transformation policy.
    \item Encode all views once with the frozen image encoder.  Rank all 64
    zero-shot posteriors, including the reference view, by predictive entropy
    and retain \(m=\max\{1,\lfloor\rho N\rfloor\}\) lowest-entropy views.
    \item Form the candidate set as the union of the top-\(K\) classes from
    the selected-view mean posterior and the reference-view posterior.  Freeze
    both the selected set \(\mathcal S\) and candidate set \(\mathcal C\).
    \item Compute the dataset-level SVD basis once, form the fixed target
    marginal \(\boldsymbol\nu\) from the frozen branch posteriors, initialize
    \(\mathbf z=\mathbf0\), solve the entropic view-to-candidate transport
    problem with ten unrolled Sinkhorn iterations, and take one AdamW step.
    \item Recompute only the prototype-side logits and return the convex
    fusion of the adapted selected-view and adapted reference-view posteriors.
\end{enumerate}
No gradient enters either pretrained encoder.  The differentiable graph
contains the shared code, normalized prototypes, logits, transport cost, and
unrolled Sinkhorn plan, while \((\boldsymbol\mu,\boldsymbol\nu)\) stay fixed.

\subsection{Default Configuration and Numerical Safeguards}
\begin{table}[t]
\centering
\footnotesize
\begin{tabularx}{\columnwidth}{@{}>{\raggedright\arraybackslash}X>{\raggedright\arraybackslash}X>{\raggedright\arraybackslash}X@{}}
\toprule
Item & Value & Scope \\
\midrule
Backbones & CLIP RN50, ViT-B/16 & Main evaluation \\
Views \(N\) & 64 (1 reference + 63 stochastic) & Per sample \\
Selection ratio \(\rho\) & 0.10 & Shared across datasets \\
Candidate depth \(K\) & 16 per branch & Union before update \\
Prompt template & ``a photo of a [CLASS].'' & Default single prompt \\
Target marginal \(\boldsymbol\nu\) & Product target, fixed & Frozen before update \\
Fusion weight \(w\) & 0.35 & Reference branch \\
Rank \(k\) & Gavish--Donoho heuristic & Dataset-specific \\
Outer steps & 1 AdamW step & Reset per sample \\
Learning rate \(\eta\) & 0.005 & Shared across datasets \\
OT regularizer \(\varepsilon\) & 0.1 & Entropic OT \\
Sinkhorn iterations & 10 & Unrolled \\
Seeds & 42, 43, 44 & SELOT/local controls \\
Random-\(m\) draws & 20 per seed & View-ranking audit \\
Probability floor & \(10^{-12}\) & Selection entropy \\
OT/log floor & \(10^{-8}\) & Cost and rescaling \\
Adam \(\epsilon_{\mathrm A}\) & \(10^{-8}\) & First update \\
\bottomrule
\end{tabularx}
\caption{Default configuration corresponding to the main-paper method.}
\label{tab:supp_config}
\end{table}

The transport cost is evaluated as log-sum-exp minus the candidate logit, and Sinkhorn denominators and logarithm arguments are lower-bounded by \(10^{-8}\). The default prompt template is ``a photo of a [CLASS].'', where
[CLASS] is replaced by the corresponding dataset class name.  Main tables use
top-1 accuracy.  ECE uses 15 equal-width confidence bins, and NLL is computed
from the reported posterior without method-specific temperature scaling.
Correction is conditioned on a wrong reference prediction; harm is
conditioned on a correct reference prediction.

\subsection{Gradient-Path Specification}
\label{sec:supp_gradient_path}
Let \(\mathbf M(\mathbf z)\) and \(\mathbf P(\mathbf z)\) denote the view--candidate cost and the plan after ten unrolled Sinkhorn iterations with fixed marginals \((\boldsymbol\mu,\boldsymbol\nu)\). SELOT differentiates through both the direct cost term and the unrolled Sinkhorn updates:
\[
\frac{d\mathcal L_{\rm OT}}{d\mathbf z}
=\frac{\partial\mathcal L}{\partial \mathbf M}\frac{d\mathbf M}{d\mathbf z}
+\frac{\partial\mathcal L}{\partial \mathbf P}
\frac{\partial \mathbf P}{\partial \mathbf M}\frac{d\mathbf M}{d\mathbf z}.
\]
The pretrained encoders, \(\mathcal S\), \(\mathcal C\), \(\boldsymbol\mu\), \(\boldsymbol\nu\), and spectral basis \(\mathbf B\) are fixed before the update and receive no gradient.

\section{Spherical Geometry of Shared Prototype Steering}
\label{sec:supp_geometry}

\subsection{Exact Cancellation Without Normalization}
Let each prototype receive a shared displacement
\(\boldsymbol\delta\in\mathbb R^d\).  For a unit visual feature \(\mathbf v\),
the unnormalized margin between classes \(a\) and \(b\) is
\begin{align}
\widetilde m_{a,b}(\mathbf v;\boldsymbol\delta)
&=s\langle\mathbf v,\mathbf t_a^0+\boldsymbol\delta\rangle
-s\langle\mathbf v,\mathbf t_b^0+\boldsymbol\delta\rangle\\
&=s\langle\mathbf v,\mathbf t_a^0-\mathbf t_b^0\rangle.
\end{align}
The shared term cancels exactly.  A common translation changes no pairwise
margin unless the shifted prototypes are subsequently normalized.

\subsection{First-Order Expansion After Normalization}
Assume \(\|\mathbf t_c^0\|_2=1\) and define
\[
\boldsymbol\phi_c(\boldsymbol\delta)
=\frac{\mathbf t_c^0+\boldsymbol\delta}
{\|\mathbf t_c^0+\boldsymbol\delta\|_2}.
\]
Since
\(
\|\mathbf t_c^0+\boldsymbol\delta\|_2
=1+{\mathbf t_c^0}^{\top}\boldsymbol\delta
+\mathcal O(\|\boldsymbol\delta\|_2^2)
\), multiplication by the reciprocal expansion gives
\begin{equation}
\boldsymbol\phi_c(\boldsymbol\delta)
=\mathbf t_c^0+
\left(\mathbf I-\mathbf t_c^0{\mathbf t_c^0}^{\top}\right)
\boldsymbol\delta+\mathcal O(\|\boldsymbol\delta\|_2^2).
\label{eq:supp_tangent_expansion}
\end{equation}
Thus a shared pre-normalization displacement becomes class-dependent through
the tangent projector at each prototype.

\subsection{Logit and Margin Jacobians}
For \(\boldsymbol\delta=\mathbf B\mathbf z\), the logit Jacobian at the
zero initialization is
\begin{equation}
J_{n,c,r}=\left.\frac{\partial\ell_c^{(n)}}{\partial z_r}
\right|_{\mathbf z=\mathbf0}
=s\left\langle\mathbf v^{(n)},
\left(\mathbf I-\mathbf t_c^0{\mathbf t_c^0}^{\top}\right)
\mathbf b_r\right\rangle.
\label{eq:supp_logit_jacobian}
\end{equation}
The derivative of the \(a\)-versus-\(b\) margin is
\(J_{n,a,r}-J_{n,b,r}\).  This is the analytic prediction compared with the
finite one-step update in Table~\ref{tab:supp_geometry_audit}.

\subsection{First AdamW Step From Zero}
With zero moment buffers,
\(\mathbf a_1=(1-\beta_1)\mathbf g\) and
\(\mathbf b_1=(1-\beta_2)\mathbf g\odot\mathbf g\).  Bias correction yields
\(\widehat{\mathbf a}_1=\mathbf g\) and
\(\widehat{\mathbf b}_1=\mathbf g\odot\mathbf g\).  Weight decay vanishes at
\(\mathbf z_0=\mathbf0\), so
\[
\hat z_r=-\eta\frac{g_r}{|g_r|+\epsilon_{\mathrm A}},
\]
which approaches \(-\eta\operatorname{sign}(g_r)\) for non-negligible
coordinates.

\begin{table}[t]
\centering
\footnotesize
\begin{tabularx}{\columnwidth}{@{}>{\raggedright\arraybackslash}Xcc@{}}
\toprule
Geometry diagnostic & ImageNet-A & ImageNet-R \\
\midrule
Spearman \(r_s\) (pred./meas.) &
0.9996 & 0.9998 \\
Direction agreement (\%) & 99.87 & 99.93 \\
Boundary-crossing AUROC & 0.956 & 0.983 \\
Unnorm.\ residual (abs.) &
\(1.8\!\times\!10^{-7}\) & \(2.1\!\times\!10^{-7}\) \\
\bottomrule
\end{tabularx}
\caption{Local-geometry audit corresponding to the ranges summarized in the
main paper.}
\label{tab:supp_geometry_audit}
\end{table}

\section{Strict Attribution of the Transport Objective}
\label{sec:supp_ot_controls}

Except for the last row, which removes candidate restriction, every row in Table~\ref{tab:supp_ot_attribution} reuses identical samples,
cached views, \(\mathcal S\), \(\mathcal C\), basis, initialization, optimizer,
one-step budget, and fusion rule.  The independent-coupling control fixes
\(P^{\rm ind}_{n,c}=\mu_n\nu_c\), retaining both marginals and the same
entropy-regularized objective without solving for a structured plan.  The
per-view CE row uses
\(-m^{-1}\sum_n\sum_c\nu_c\log p_c^{(n)}\).  Hence it separately tests the
cost-only factorized objective.

\begin{table}[!htbp]
\centering
\footnotesize
\setlength{\tabcolsep}{3pt}
\begin{tabularx}{\columnwidth}{@{}>{\raggedright\arraybackslash}Xccc@{}}
\toprule
Matched objective & Avg. & \(\Delta\) & Paired 95\% CI \\
\midrule
SELOT (OT + product target) & \textbf{63.86} & -- & -- \\
Independent coupling \(P^{\rm ind}\) & 62.91 & $-$0.95 &
[$-$1.18, $-$0.72] \\
Per-view CE to the same \(\nu\) & 62.74 & $-$1.12 &
[$-$1.39, $-$0.86] \\
Weighted marg.\ entropy & 62.63 &
$-$1.23 & [$-$1.51, $-$0.95] \\
OT, uniform target & 62.21 & $-$1.65 &
[$-$1.94, $-$1.37] \\
Product target, no \(\mathcal C\) restriction & 62.48 &
$-$1.38 & [$-$1.69, $-$1.08] \\
\bottomrule
\end{tabularx}
\caption{Strict matched-objective attribution.  All non-objective components
are fixed, and intervals preserve sample pairing.}
\label{tab:supp_ot_attribution}
\end{table}

Paired intervals are computed by resampling test indices with replacement
10,000 times while preserving method pairing.  The five-dataset interval uses
a hierarchical bootstrap: datasets are resampled first and samples within
each selected dataset second.  This sample-level interval is reported
separately from across-seed standard deviation because the two quantify
different uncertainty sources.

\section{Design Details of the Transport Objective}
\label{sec:supp_ot_design}

This appendix expands the transport objective of the main text. It contains
no new experimental results; the numerical example is illustrative.

\subsection{Role of Each Marginal}
Without the column constraint, the problem splits into \(m\) independent
problems in which every view sends nearly all of its mass (all of it as \(\varepsilon\to0\)) to its own cheapest class,
so the objective reduces to per-view self-training and the views no longer
constrain one another.  The column constraint fixes the mass each candidate
receives at \(\nu_c\): a class backed by few views and by neither branch cannot
absorb much mass, while a class with large target mass draws support even from
views that rank it second.  Without the row constraint, the cheapest views
would absorb most of the mass, and one confident view could dominate the
update.  The uniform \(\boldsymbol\mu\) also avoids weighting views by
confidence a second time, after confidence has already been used for
selection.

\subsection{Soft Labels and the Choice of Cost}
In Eq.~\eqref{eq:soft_label}, with \(\mathbf P\) held fixed, the gradient with respect to the logits of view
\(n\) is \(\mu_n(\mathbf p^{(n)}-\mathbf q_n)\), with \(\mathbf q_n\) set to
zero outside \(\mathcal C\); candidates whose soft label exceeds their current
probability are raised.  The cost \(-\log p\) is chosen so that the transport term is a cross-entropy: if
\(\mathbf P\) assigned each view to a single class, the transport term would
be ordinary cross-entropy.  The cost is normalized over all \(C\) classes
before the candidate columns are gathered.  As \(\varepsilon\to\infty\), the
entropic plan tends to \(\boldsymbol\mu\boldsymbol\nu^{\top}\), which is why
the independent-coupling control in Appendix~\ref{sec:supp_ot_controls}
isolates the compatibility-dependent assignment.  The full gradient also passes through \(\mathbf P\) via the unrolled Sinkhorn iterations while \(\boldsymbol\nu\) remains fixed (Appendix~\ref{sec:supp_gradient_path}).

\subsection{Product Target Versus Majority}
If four of six selected views favor class \(a\) and two favor \(b\), with, e.g.,
\(\mathbf p^{\mathrm{sel}}=(0.6,0.4)\) on \(\{a,b\}\), a reference prediction
of \((0.1,0.9)\) gives \(\boldsymbol\nu\propto(0.06,0.36)\): the minority
class \(b\) receives more mass.  The target therefore does not follow the
majority of selected views.  When the reference view is confidently wrong and
the correct class is supported only by transformed views, the same product
suppresses that class (Appendix~\ref{sec:supp_reference_failure}).

\subsection{Worked Example}
\begin{table}[t]
\centering
\footnotesize
\setlength{\tabcolsep}{7pt}
\renewcommand{\arraystretch}{1.18}
\begin{tabular}{@{}lccc@{}}
\toprule
 & Class 1 & Class 2 & Class 3 \\
\midrule
\(\mathbf p^{(A)}\) & 0.70 & 0.20 & 0.10 \\
\(\mathbf p^{(B)}\) & 0.20 & 0.70 & 0.10 \\
\(\mathbf p^{\mathrm{sel}}\) & 0.45 & 0.45 & 0.10 \\
\(\mathbf p^{\mathrm{ref}}\) & 0.30 & 0.60 & 0.10 \\
\(\boldsymbol\nu\) & 0.325 & 0.651 & 0.024 \\
\midrule
\(\mathbf P_{A,\cdot}\) & 0.325 & 0.151 & 0.024 \\
\(\mathbf P_{B,\cdot}\) & 0 & 0.500 & 0 \\
\midrule
\(\mathbf q_A\) & 0.65 & 0.30 & 0.05 \\
\(\mathbf q_B\) & 0 & 1.00 & 0 \\
\bottomrule
\end{tabular}
\caption{Worked example with two retained views, \(\boldsymbol\mu=(0.5,0.5)\),
and \(\varepsilon=0.1\). Values are rounded. \(\mathbf P\) is the entropic plan computed to convergence and
\(\mathbf q_n=\mathbf P_{n,\cdot}/\mu_n\).  SELOT uses ten Sinkhorn iterations,
whose plan approaches this one only as the marginal residuals vanish.}
\label{tab:toy}
\end{table}
Table~\ref{tab:toy} traces the objective on two retained views and three
candidates.  The selected-view mean \((0.45,0.45,0.10)\) does not say which
view supports which class; the plan does.  View \(B\) sends nearly all its mass to
class~2.  Class~2 needs more mass than \(B\) can supply, so view \(A\)
contributes 0.151 while keeping most of its mass on class~1.  The soft
labels therefore raise class~2 for both views but move view \(A\) only partly,
a per-view target that no objective computed from the mean alone provides.

\section{Held-Out Mechanism Experiments}
\label{sec:supp_mechanism}

This appendix reports mechanism diagnostics that do not enter any main table.
They run on 7,298 held-out training-side images from the ten transfer domains,
with no test labels and no test images. Their common diagnostic setting uses
the general single prompt, six retained views out of 64, the shared low-rank
code, the fixed normalized product target, ten log-domain Sinkhorn iterations
with \(\varepsilon=0.5\), and one AdamW step of size \(0.025/\sqrt{k}\) with
\(w=0.40\). These values differ from Table~\ref{tab:supp_config}, so the
measurements below complement rather than replace the matched main-table
controls in Appendix~\ref{sec:supp_ot_controls}.

\subsection{Relative Geometry of Candidate Prototypes}

A shared displacement acts on every class before normalization.
How far the prototypes move and how much their relative angles change
are therefore distinct questions. Let \(T\) contain the unit prototypes
as rows and let \(G=T_{\mathcal C}T_{\mathcal C}^{\top}\) be the Gram
matrix on the fixed candidate set. We measure displacement by
\(\|\Delta T\|_F\) and relative distortion by
\(\|\Delta G\|_F/\|G\|_F\), with differences taken after normalization.

\begin{table}[t]
\centering
\footnotesize
\begin{tabular}{@{}llrr@{}}
\toprule
View selection & Code & Displacement & Distortion \\
\midrule
Agreement & Shared & 0.245 & 0.49\% \\
           & Class-specific & 0.218 & 1.14\% \\
\midrule
Diversity & Shared & 0.245 & 0.48\% \\
          & Class-specific & 0.230 & 1.14\% \\
\bottomrule
\end{tabular}
\caption{Prototype changes after one update, averaged across ten
transfer domains, two backbones, and three seeds. Both measurements
precede output fusion.}
\label{tab:relative_geometry}
\end{table}

To test whether geometric preservation holds across both homogeneous and
diverse view sets, we compare two exploratory selectors distinct from the
main paper's entropy-only selection. Agreement ranks views by increasing
\(h_n + \operatorname{JS}(\mathbf{p}^{(n,0)} \parallel \mathbf{p}^{\mathrm{ref},0})\),
where \(h_n\) is predictive entropy and \(\operatorname{JS}\) denotes the
Jensen--Shannon divergence. Diversity starts with the lowest-entropy view and
greedily maximizes the minimum Jensen--Shannon divergence to the views already
chosen among the 24 lowest-entropy candidates. Within each selector we vary
only whether the code is shared or class-specific.

Under both selectors, shared steering moves the prototypes slightly
farther while changing their pairwise cosine similarities by less than
half as much (Table~\ref{tab:relative_geometry}). This observation
complements the tangent-space calculation in Appendix~\ref{sec:supp_geometry}:
comparing code norms alone would miss it, because the shared component is
broadcast to every class and then renormalized. The shared component can move
many prototypes together while normalization still changes individual class
margins.

\subsection{Updating Only Disagreeing Samples}

Because the reference and selected-view branches usually agree on the top
class, and because a convex fusion of two branches that agree rarely changes
the prediction, the update can be restricted to samples where
\(\arg\max\mathbf p^{\mathrm{ref},0}\neq\arg\max\mathbf p^{\mathrm{sel},0}\).
Under the setting of this appendix, with the agreement selector of the
previous subsection, that condition skips 77.38\% of samples
for ResNet-50 and 83.52\% for ViT-B/16, and the compressed batch reproduces
the uncompressed predictions exactly: 0 of 43,788 sample-seeds change. Peak
memory attributable to adaptation falls from 205.1\,MB to 43.2\,MB for
ResNet-50 and from 105.0\,MB to 16.2\,MB for ViT-B/16, approaching the
no-update baseline.

The wall-clock effect is negligible and should not be reported as a speedup.
On the eight-GPU H20 nodes used for this diagnostic, with batch size 64,
end-to-end time per batch is 974.4\,ms versus 975.1\,ms for ResNet-50 and
6303.7\,ms versus 6309.5\,ms for ViT-B/16, because encoding 64 views accounts
for more than 99\% of it; at nine to thirteen active samples per batch, the
eager adaptation step is dominated by kernel-launch and synchronization
overhead and is in fact marginally slower. These timings come from different
hardware than Table~\ref{tab:efficiency} and are not comparable with it.

\section{Spectral Bottleneck Details}
\label{sec:supp_spectral}

\begin{figure*}[t]
\centering
\includegraphics[width=0.92\textwidth]{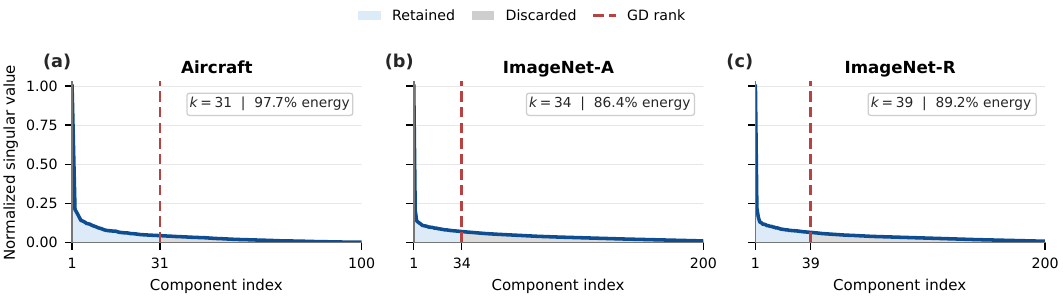}
\caption{Complete prototype spectra for Aircraft, ImageNet-A, and ImageNet-R.
Dashed lines indicate ranks 31, 34, and 39, retaining 97.7\%, 86.4\%, and
89.2\% of spectral energy, respectively.}
\label{fig:supp_spectra}
\end{figure*}

The Gavish--Donoho threshold is used as a label-free rank-selection heuristic,
not as a claim that the chosen rank is accuracy-optimal.  For singular values
\(\{\sigma_i\}_{i=1}^q\), \(q=\min(C,d)\), and
\(\beta=\min(C,d)/\max(C,d)\), we retain values above
\(\omega(\beta)\operatorname{median}_i(\sigma_i)\), where
\(\omega(\beta)=0.56\beta^3-0.95\beta^2+1.82\beta+1.43\), enforcing
\(k\ge1\)~\cite{gavish2014optimal}.  The rule was derived for recovering a
low-rank matrix observed under additive noise of unknown level: the median
singular value estimates the noise level, and \(\omega(\beta)\) sets how far
above it a singular value must lie to be kept, with a larger factor for
nearly square matrices, whose pure-noise singular values spread more widely.
For ImageNet-A, \(C=200\), \(d=512\), \(\beta=0.39\), and
\(\omega(\beta)\approx2.03\), which keeps \(k=34\) directions.
Figure~\ref{fig:supp_spectra} shows the full spectra for three datasets and
Table~\ref{tab:supp_dataset_ranks} the selected rank of each dataset.

\begin{table}[t]
\centering
\footnotesize
\setlength{\tabcolsep}{5pt}
\begin{tabular}{@{}lrrr@{}}
\toprule
Dataset & Classes & Rank & Energy (\%) \\
\midrule
ImageNet & 1000 & 111 & 93.1 \\
ImageNet-A & 200 & 34 & 86.4 \\
ImageNet-V2 & 1000 & 111 & 93.1 \\
ImageNet-R & 200 & 39 & 89.2 \\
ImageNet-Sketch & 1000 & 111 & 93.1 \\
Caltech101 & 100 & 17 & 84.9 \\
Pets & 37 & 10 & 87.6 \\
Cars & 196 & 52 & 96.7 \\
Flowers102 & 102 & 20 & 84.5 \\
Food101 & 101 & 19 & 86.3 \\
Aircraft & 100 & 31 & 97.7 \\
SUN397 & 397 & 77 & 95.5 \\
DTD & 47 & 8 & 90.2 \\
EuroSAT & 10 & 3 & 92.5 \\
UCF101 & 101 & 20 & 88.8 \\
\bottomrule
\end{tabular}
\caption{Dataset-wise automatic bottleneck ranks.  The mean number of
sample-specific optimized coordinates is 44.2 across these 15 datasets.}
\label{tab:supp_dataset_ranks}
\end{table}

The selected dimension varies substantially with prototype geometry rather
than with a manually assigned dataset category.  The retained ranks range
from 3 on EuroSAT to 111 on the ImageNet variants, while the mean remains only
44.2 coordinates.  The energy column is descriptive rather than a fixed
retention target: the same singular-value rule can retain different energy
fractions because the spectra have different shapes.  This distinction is why
the main paper reports both the low-rank ablation and the dataset-wise ranks.

\section{Candidate Support and Transport Diagnostics}
\label{sec:supp_transport_diagnostics}

\begin{table}[!htbp]
\centering
\footnotesize
\begin{tabularx}{\columnwidth}{@{}>{\raggedright\arraybackslash}Xc@{}}
\toprule
\multicolumn{2}{@{}l}{\textbf{(a) Candidate-support audit}} \\
Statistic & Value \\
\midrule
Reference top-16 true-class recall & 96.20\% \\
Selected-view top-16 true-class recall & 96.40\% \\
Union true-class recall & 97.76\% \\
Mean union size & 19.65 \\
Samples without true-class support & 2.24\% \\
\bottomrule
\end{tabularx}
\smallskip
\begin{tabularx}{\columnwidth}{@{}>{\raggedright\arraybackslash}Xcc@{}}
\toprule
\multicolumn{3}{@{}l}{\textbf{(b) Sample-level transport diagnostics}} \\
Diagnostic & Final correct & Final wrong \\
\midrule
True-class target mass & 0.961 & 0.078 \\
Mean true-class OT cost & 0.222 & 4.487 \\
Dominant-view share & 0.177 & 0.500 \\
\bottomrule
\end{tabularx}
\caption{ImageNet-R support and transport audits.  Panel (a) reports the
three-seed candidate-support audit for ViT-B/16; panel (b) uses the
visualization subset.}
\label{tab:supp_candidate_support}
\label{tab:supp_ot_diagnostics}
\end{table}

The mean union size of 19.65 implies an average overlap of
\(16+16-19.65=12.35\) classes between the two branches.  The union therefore
adds only 3.65 candidates beyond either top-16 list on average, yet raises
true-class coverage by 1.56 points over the reference list.  For the remaining
2.24\% of samples, the true class receives no direct supervision through the
candidate-restricted OT objective.  Panel (b) complements this set-level audit:
final-correct samples assign substantially more target mass and lower cost to
the true class, whereas final-wrong samples concentrate a larger share of that
mass in one dominant view.  These are descriptive diagnostics of the fitted
plan, not additional inputs to inference.

The active-support visualization in the main paper omits candidate columns
receiving less than 1\% of total transport mass for readability.  This display
threshold is applied only after inference and does not change the transport
problem, candidate set, or prediction.

\section{Reference-View Failure Decomposition}
\label{sec:supp_reference_failure}

The product target intentionally favors agreement, but its boundary case is a
confidently wrong reference view whose correct alternative is supported only
by transformed observations.  Table~\ref{tab:supp_reference_conditions}
separates this case rather than averaging it into overall accuracy.

\begin{table}[!htbp]
\centering
\footnotesize
\setlength{\tabcolsep}{3pt}
\begin{tabularx}{\columnwidth}{@{}>{\raggedright\arraybackslash}Xcccc@{}}
\toprule
\multicolumn{5}{@{}l@{}}{\textbf{(a) By reference and selected-view correctness}} \\
Reference condition & Frac. (\%) & SELOT & Indep. & \(\Delta\) \\
\midrule
Reference correct & 60.9 & 91.7 & 91.1 & $+$0.6 \\
Ref.\ wrong, sel.\ correct & 17.4 & 46.8 & 43.9 & $+$2.9 \\
Ref.\ wrong, sel.\ wrong & 21.7 & 8.6 & 8.4 & $+$0.2 \\
\midrule
\multicolumn{5}{@{}l}{\textbf{(b) Reference-wrong cases by confidence quartile}} \\
Statistic & Q1 (lowest) & Q2 & Q3 & Q4 (highest) \\
\midrule
SELOT corr.\ (\%) & 38.4 & 33.1 & 25.8 & 14.6 \\
Indep.\ corr.\ (\%) & 36.7 & 30.9 & 23.6 & 15.1 \\
True class \(\in\mathcal C\) (\%) & 99.1 & 98.4 & 96.8 & 91.0 \\
\bottomrule
\end{tabularx}
\caption{Reference-view failure decomposition.  Panel (b) orders
reference-wrong samples from lowest to highest reference confidence; the Q4
pattern exposes the boundary of the agreement-biased target.}
\label{tab:supp_reference_conditions}
\label{tab:supp_reference_confidence}
\end{table}

The quartile analysis isolates the boundary identified in the main paper.
As reference confidence rises from Q1 to Q4, candidate-union coverage falls
from 99.1\% to 91.0\% and SELOT correction falls from 38.4\% to 14.6\%.
Moreover, the structured plan is slightly weaker than the independent
coupling in Q4, despite being stronger in Q1--Q3.  This sign reversal narrows
the claim: the agreement-biased target is useful when transformed and
reference evidence remain reconcilable, but it does not resolve a highly
confident reference error when the correct alternative has weak support.

\section{Dataset and Efficiency Disclosure}
\label{sec:supp_dataset_efficiency}

\subsection{Dataset and Evaluation Accounting}
Table~\ref{tab:supp_datasets} records the class counts and test denominators
used by the unified protocol.  The five ImageNet-family evaluations measure
the in-distribution source and four natural distribution shifts; the other ten
datasets measure transfer across object, scene, texture, action, and remote-sensing
recognition.  Dataset-specific preprocessing and stochastic view
construction follow the same benchmark implementation as the main paper.
The view budget, selection ratio, candidate depth, and optimizer are shared, while the spectral rank depends on the frozen prototypes.

\begin{table}[t]
\centering
\footnotesize
\setlength{\tabcolsep}{7pt}
\begin{tabular}{@{}lrr@{}}
\toprule
Dataset & Classes & Test \\
\midrule
ImageNet & 1000 & 50,000 \\
ImageNet-A & 200 & 7,500 \\
ImageNet-V2 & 1000 & 10,000 \\
ImageNet-R & 200 & 30,000 \\
ImageNet-Sketch & 1000 & 50,889 \\
Caltech101 & 100 & 2,465 \\
Pets & 37 & 3,669 \\
Cars & 196 & 8,041 \\
Flowers102 & 102 & 2,463 \\
Food101 & 101 & 30,300 \\
Aircraft & 100 & 3,333 \\
SUN397 & 397 & 19,850 \\
DTD & 47 & 1,692 \\
EuroSAT & 10 & 8,100 \\
UCF101 & 101 & 3,783 \\
\bottomrule
\end{tabular}
\caption{Dataset cardinalities and benchmark test-set sizes used by the
unified evaluation protocol.}
\label{tab:supp_datasets}
\end{table}

\subsection{Resource-Measurement Boundary}
We profile ImageNet on one RTX 5090 (32 GB) with 64 views for adaptation and one for CLIP. Each of five runs uses 20 warm-up and 100 timed samples. We synchronize the device around each timed region and reset peak memory before each method. SELOT stores image features and the prototype and OT graph. Only the \(k\) steering coordinates are optimized.

Baseline accuracy, except for A-TPT, comes from the unified benchmark; latency and memory are measured locally. Timing statistics summarize five runs, while accuracy statistics summarize three seeds.

\subsection{Scope of the Reported Analyses}
The evaluation covers episodic, single-sample, closed-set adaptation with a
fixed view budget. The geometric analysis describes one-step updates, and the
Gavish--Donoho rule provides label-free rank selection. Support, transport-mass,
and confidence-quartile analyses are descriptive summaries of prediction
behavior. Paired bootstrap intervals quantify sample-level uncertainty under
matched predictions; seed standard deviations quantify variation from
stochastic view generation.

\subsection{Implementation Cross-Checks}
The implementation preserves three distinctions that are easy to lose in a
reimplementation.  First, the negative-log-probability cost is normalized over
all \(C\) classes before candidate columns are gathered; applying a softmax
only within \(\mathcal C\) would change both the objective and its gradient.
Second, the source marginal is uniform over the retained views, while the
product target is masked to \(\mathcal C\), floored, and renormalized.  The
Sinkhorn kernel and all rescaling denominators use the reported \(10^{-8}\)
floor, and the entropy term remains part of the differentiable loss.

Third, all 64 image features are encoded once and reused during adaptation.
The prototype basis is dataset-level state, whereas the steering code, AdamW
buffers, selected-view indices, candidate mask, and transport variables are
sample-specific state.  The latter are reset for the next image.  Within an
episode, view ranking and candidate construction are not repeated after the
update, so the adapted classifier cannot retroactively change the evidence set
used to supervise it.  These checks complete the numerical and state-reset
semantics behind the higher-level procedure in Appendix~\ref{sec:supp_reproducibility}.

\end{document}